\documentclass{article}
\usepackage[dblblindworkshop,final]{neurips_2026}
\usepackage[T1]{fontenc}

\usepackage{booktabs}\usepackage{array}
\usepackage{graphicx}
\usepackage{microtype}
\usepackage{xcolor}
\usepackage{pdflscape}
\usepackage{flafter}
\usepackage{placeins}
\usepackage{float}
\usepackage{xurl}
\usepackage[hidelinks]{hyperref}
\newcommand{\doi}[1]{doi: \begingroup\urlstyle{rm}\href{https://doi.org/#1}{\nolinkurl{#1}}\endgroup}

\definecolor{navy}{HTML}{17334A}
\definecolor{blueL}{HTML}{486581}
\definecolor{blueF}{HTML}{F0F4F8}
\definecolor{blueB}{HTML}{9FB3C8}
\definecolor{grayF}{HTML}{F5F5F5}
\definecolor{grayB}{HTML}{D4D4D4}
\definecolor{mute}{HTML}{737373}
\definecolor{pointF}{HTML}{FFCC00}
\definecolor{pointOn}{HTML}{171717}

\workshoptitle{AgenticOS: Co-designing Systems and ML Foundations of an OS Layer for Agentic AI}

\title{The Resource That Is Not on the List:\\
Human Attention in an Operating System Layer for Agentic AI}

\author{Taewan Goo \quad GwonYul JO \quad TaeHyung Kim\\
Department of R\&D, BioNexus Inc.\\
Suite 1104, Gwanggyo Business Center, 156 Gwanggyo-ro\\
Yeongtonggu, Suwon-si, Gyeonggi-do, 16506 Republic of Korea}

\hypersetup{pdftitle={The Resource That Is Not on the List: Human Attention in an Operating System Layer for Agentic AI},pdfauthor={Taewan Goo, GwonYul JO, TaeHyung Kim}}
\begin{document}
\maketitle

\begin{abstract}
Agentic scientific systems can generate large numbers of hypotheses and candidates, yet people still review the results and decide which to accept, and the reliability of the research rests on that review. Recent agent operating systems already recognize human approval authority, and one lists human review slots as scheduling targets. Turning that recognition into system behavior, however, requires records of the work assigned to people and explicit units for interpreting those records. We therefore argue that human attention should be treated as a measurable, managed resource. To assess how far current research records let these demands be observed, we conducted an exploratory annotation of 46 papers in which an AI system generated hypotheses or candidates, on four items: candidates generated, advanced (and by whom), tested, and whether the success criterion was fixed in advance. Each item was reported in at most 16 of the 46 papers, and only 5 reported a success criterion fixed in advance. Even where counts were reported, the five papers whose counts allowed a success-to-candidate ratio did not share units or populations. The three agent OS proposals we compared provide for approval or authorization of actions but not the load placed on a particular person. This human work should therefore first become measurable and reviewable within the systems where it takes place. To close these gaps, we propose an interface design with five requirements that connect records of human work to explicit management policies. We then present Nexus Open Science (NOS), a research workflow application we built from this design, which implements its recording side; per-person attention accounting has not been verified in it. Measuring the attention demands that agentic systems place on people, and evaluating the policies that use those measurements, remain empirical tasks.
\end{abstract}

\section{Introduction}
\label{sec:introduction}

Much of the research process is already automated. The AI Scientist writes full papers from its own ideas and experiments~\citep{aiscientist2024}, Co-Scientist generates and ranks hypotheses~\citep{coscientist2026}, agents in the Virtual Lab designed new SARS-CoV-2 nanobodies~\citep{virtuallab2025}, and Agent Laboratory and Robin automate further research stages~\citep{agentlab2025,robin2025}. Whether such output becomes reliable evidence still depends on human checks. An audit of 111 million references across 2.5 million papers found a sharp rise in non-existent references following widespread LLM adoption, and preprint moderation and journal publication caught only a fraction of them~\citep{hallucitations2026}. When an autonomous laboratory's reported syntheses were manually reanalysed, 36 of the 40 originally claimed successes were confirmed and four were left inconclusive~\citep{alabcorrection2026}. Even in automated systems, people decide which outputs to accept; Co-Scientist's hypotheses, for example, were evaluated by clinicians (Appendix~\ref{app:apps}). Meanwhile, preprint volumes and AI-generated submissions are rising (Appendix~\ref{app:pressure}).

Most of these systems are multi-agent: Co-Scientist and Robin describe themselves as multi-agent systems, and the Virtual Lab rests on a multi-agent architecture. Agent operating system (OS) layers are being built to run such systems in general, rather than one framework at a time: they coordinate when many concurrent agents run, which resources they can use, and what their actions leave on record. AIOS separates resources and model services from agent applications and schedules concurrent agents~\citep{aios2024}; AOS treats semantic resources, including human-approval capacity, as managed resources~\citep[p.~22, \S6.14]{aos2026}; Towards an Agent OS calls for quotas on tokens, tool calls, time, and cost~\citep{towardsagentos2026}; and HiveMind and ACP add scheduling and admission control for concurrent agent workloads~\citep{hivemind2026,acp2026}. If automated research runs on such layers, they are also where its human checks would have to be scheduled and recorded.

In the cases above, reliability depended on someone examining the output closely, and that examination takes human attention, which does not grow with compute as generation does. We therefore argue that human attention should be treated as a resource of the OS layer that already schedules agent work: its demands, the work of understanding evidence, judging it, and reviewing results, should be measured and managed alongside machine work. Counting outputs does not show how much review a workflow creates or how much human work goes into each adopted result. Attention itself cannot be recorded directly, but a system can log the review and decision tasks it assigns to people, and these logs are where this paper starts.

This paper proceeds in four steps, and the Results follow the same order. First, we identify the gaps in existing work (Section~\ref{sec:gap}). Published papers report the human steps of their workflows only partially, and agent OS proposals provide for approval or authorization of actions but not the attention it demands. Second, we propose an interface design to close those gaps (Section~\ref{sec:interface}). Because attention itself is not directly observed, it starts from records of human work and states five requirements that connect such records to management policies. Third, we present Nexus Open Science (NOS), a research workflow application we built from this design, which implements its recording side (Section~\ref{sec:nos}). Finally, we set out the measurements and policy evaluations that remain (Section~\ref{sec:limitations}).

\section{Method}
\label{sec:evidence}

The study rests on three lines of work. We first compared how AI-driven discovery studies report their results, annotating each to test whether its report records enough of the human work behind a result, such as who selected candidates and how many were tested, for that work to be measured. We then compared agent OS proposals, where such research would run, to see how they treat human decisions. Finally, we designed interface requirements from the gaps these two lines of work revealed, and built NOS from them.

\paragraph{Comparing how AI-driven discovery studies report their results.} We collected papers published from 2023 onward in which an AI system generated hypotheses or candidates and at least one was validated by wet-lab experiment or public-data analysis. We searched OpenAlex with 11 queries, adding four papers known in advance to be eligible, then searched arXiv with 6 queries and collected works citing five anchor systems, and screened the results by keyword and against these criteria. Of the 46 included papers, 29 came from the first OpenAlex search, 10 from the citation search, and 7 from arXiv. Thirty-four were read in full text and twelve only as abstracts. We annotated each paper on four pre-registered items (reported / partial / not reported): generated candidates (D1), candidates advanced and who selected them (D2), candidates actually tested (D3), and whether the success criterion was fixed before results were seen (D4). Annotation followed four steps. (1) Two language models annotated every paper independently, quoting the supporting text, and a fixed rule resolved disagreements by adopting the value consistent with the quoted evidence, otherwise the more conservative level. (2) The authors re-annotated a blinded sample of 9 papers, chosen mostly from disagreements. (3) A language model re-checked each label in that sample against the paper text and changed 9 of the 36 labels, including some D4 labels. (4) The authors re-searched the full text of items still marked absent and upgraded three, raising D1 from 15 to 16 papers and D4 from 3 to 5 (Appendix~\ref{app:coding}). We then counted the papers reporting each item, and for the five papers that allowed a ratio of successes to generated candidates, we checked whether the two numbers referred to the same population.

\paragraph{Comparing agent OS proposals.} We read the full texts of three agent OS proposals (AIOS, AOS, and Towards an Agent OS), recorded where each describes managed resources and human-related mechanisms such as approval and review capacity (Table~\ref{fig:resources}, Appendix~\ref{app:scans}), and asked whether each specifies how a particular person's review load is counted. We also compared them with six related works that model human workload, limit agent execution, or verify agent output, namely FALCON, DeCCaF, an oversight-capacity analysis, HiveMind, ACP, and CARTOGRAPH. These were chosen by purposive sampling rather than a systematic search (Appendix~\ref{app:neighbours}).

\paragraph{Designing the interface and NOS.} From the gaps found by the two comparisons, we first defined a record of human work and then five requirements that make it enforceable. Each requirement answers one of the gaps. For each requirement we adopted an established mechanism where one exists and stated what remains. We designed NOS from these requirements around three choices. First, execution is separated from accountability. AIPOCH's open-science runtime executes agents and tools, and NOS holds the research records and decision boundaries, which gives the system the three parts used in Section~\ref{sec:nos}. Second, results are recorded with content-hashed records of what produced them, so that a decision can name the evidence it concerns and an outside party could check it, the basis for external verifiability. Third, human decisions are typed as review, adoption, hold, or stage decision, recorded with actor, time, and the evidence concerned, and gated. Adopting a direct analysis requires a prior review of the same run, which supports a closed decision set, and a stage decision sets what work is queued next, the point where attention accounting would attach. Section~\ref{sec:nos} reports how far each requirement is met and what remains, including expiring delegation, for which no basis has been verified.

\section{Results}
\label{sec:results}

\subsection{Gaps in existing work}
\label{sec:gap}

\begin{figure}[t]
\centering
\includegraphics[width=\textwidth]{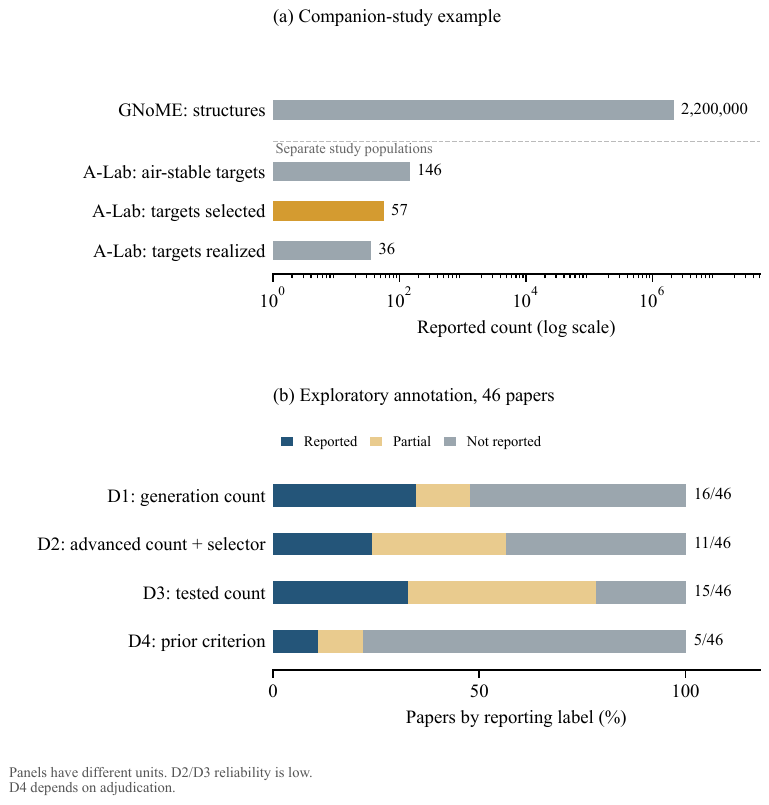}
\caption{Author-created summaries with different units. (a) GNoME structures predicted to be stable against previously known materials~\citep[p.~1]{gnome2023} and A-Lab target counts~\citep[pp.~7--8]{alab2023}; the 36 confirmed syntheses follow the correction~\citep{alabcorrection2026}. (b) Our annotation counts for 46 papers. D2 and D3 have low annotator agreement, and D4 (when the success criterion was fixed) is not a funnel stage.}
\label{fig:funnel}
\end{figure}

\paragraph{AI-driven discovery studies.} We asked whether previous research in AI-driven discovery reports enough to judge how much human judgment and attention went into validating its candidates. Two connected studies, published together, show what is missing (Figure~\ref{fig:funnel}a). GNoME reported 2.2 million structures predicted to be stable~\citep[p.~1]{gnome2023}. A-Lab, drawing on Google DeepMind stability data alongside the Materials Project, selected 57 synthesis targets and confirmed 36 syntheses~\citep[pp.~2, 7--8]{alab2023}, the last count as corrected~\citep{alabcorrection2026}. The reports give these counts, but not how much human time or effort the selection of the 57 targets took. Without this information, the human work behind the 36 syntheses cannot be measured. Our four annotation items (Section~\ref{sec:evidence}) ask for information on which such a measurement would build.

Our annotation of 46 papers shows that even this information is often missing (Figure~\ref{fig:funnel}b). More than half did not report how many candidates were generated (D1, not reported in 24, reported in 16), so the pool from which people selected cannot be sized. The selection step itself, how many candidates were advanced and who selected them (D2), was reported in full by 11 papers and in part by 15. The number of candidates actually tested (D3) was reported in full by 15 and in part by 21. Whether the success criterion was fixed before results were seen (D4) was reported by only 5 papers and not at all by 36. The 34 papers annotated from full text show the same pattern (14, 10, 13, and 5 reported), and the twelve annotated from abstracts alone may understate reporting. Each item was missing or only partly reported in at least 30 of the 46 papers.

A natural way to estimate this human work would be a yield, the number of successes divided by the number of candidates generated, since a low yield suggests that many candidates had to be judged for each success. Only five papers had labels that permitted this ratio. In each, checking the source showed that the two counts can refer to different objects, populations, or generation rounds (Appendix~\ref{app:coding}). In GPT-Lab, for example, the denominator of 18 counts filtered reagents, whereas the numerator is a completed sensor~\citep[pp.~3 and 6]{gptlab2023}. The ratio also differs from the success rate among candidates actually tested, so even these five papers do not show how many candidates people had to judge for each success.

\paragraph{Agent OS proposals.} The three agent OS proposals introduced in Section~\ref{sec:introduction} leave a related gap (Table~\ref{fig:resources}). All three require approval or elevated authorization for some agent actions, and AOS also treats approval capacity as a resource, schedules review slots, and records what an accountable role saw and decided. None, however, defines a record of the reviews a particular person still owes, from the moment each obligation is created until it is resolved. Without such a record, one person's review load cannot be counted.

Methods that manage human workload or agent execution do exist outside these three proposals, and they show what such a record would make possible (Appendix~\ref{app:neighbours}). FALCON models a simulated expert's fatigue when deferring tasks to them~\citep{falcon2026}, DeCCaF assigns tasks within each expert's capacity~\citep{deccaf2024}, and an oversight-capacity analysis uses simulated reviewer reliability to compare load-aware escalation policies~\citep{oversightcapacity2026}. HiveMind and ACP control when agents run and which work they admit~\citep{hivemind2026,acp2026}. None of the papers we selected calibrates these controls to reviewers' obligations in scientific work. To apply these methods to AI-driven discovery, a system would first need to know, for each person, which reviews are still waiting, on which evidence, and since when. With that record it could assign, prioritize, or batch reviews, or hold back new work when a reviewer is overloaded. The AI-driven discovery studies we annotated do not report such a record, and the agent OS proposals do not keep one.

The two comparisons leave three gaps. First, the AI-driven discovery studies we annotated often do not fully record which selection decisions people made and who made them. Second, published reports cannot reconstruct the human understanding, judgment, and review behind a result, so an outside party cannot check that work from the reports alone. Third, the agent OS proposals provide for approval or authorization but do not record one person's review load. Closing these gaps requires a record kept by the system in which the work takes place, identifying the decision, the person who must make it, and the evidence it concerns. Section~\ref{sec:interface} builds the interface from these gaps.

\subsection{Interface design}
\label{sec:interface}

We propose an interface with two parts. The first is a record of human work. Each record names who must decide, what kind of decision is required, which evidence revision it concerns, and when the obligation is created and resolved. The second is five requirements that turn such records into enforceable policy. Table~\ref{tab:gaps} links each of the three gaps to the design questions it raises and to the requirement that answers each. The intent is to make the human understanding, judgment, and review behind a result visible to the system, so that this work cannot be skipped, can be checked by others, and can be managed as a resource rather than assumed.

\begin{table}[t]
\caption{From gaps to requirements. Each gap from Section~\ref{sec:gap} raises one or two design questions, and each question is answered by one interface requirement.}
\label{tab:gaps}
\centering\small
\begin{tabular}{@{}>{\raggedright\arraybackslash}p{0.30\linewidth}>{\raggedright\arraybackslash}p{0.42\linewidth}>{\raggedright\arraybackslash}p{0.22\linewidth}@{}}
\toprule
Gap (Section~\ref{sec:gap}) & Design question & Requirement \\
\midrule
Selection decisions and who made them often go unrecorded & Which decisions must involve a person? & A closed decision set \\
 & How is the work these decisions govern kept from going around them? & Non-bypassable placement \\
\midrule
Outsiders cannot check human work from reports alone & How can an outside party check decision records? & External verifiability \\
\midrule
None of the three agent OS proposals counts a person's review load & How is a unit of human work recorded and used? & Attention accounting \\
 & How does a grant of authority to an agent end, so that new work returns to a person? & Expiring delegation \\
\bottomrule
\end{tabular}
\end{table}

\paragraph{The record of human work.}\label{sec:measurement} Attention cannot be observed by counting decisions, so the record counts its demands over a review occasion (a declared review period: a session or time window); review time, interruptions, perceived effort, and decision quality need separate measurement. In an acute myeloid leukemia drug-repurposing example, Co-Scientist reports under an hour of a clinician's time to set the initial goal and about three hours to review and select candidates for in vitro testing~\citep[p.~37; author-reported, not measured]{coscientist2026}. Systematic-review research recorded screening time~\citep[p.~6]{shemilt2016}, and clinical alert research relates advisories per encounter to acceptance~\citep[p.~6]{ancker2017}; we take from them only the need for explicit units, since acceptance is not accuracy and the clinical findings are mixed (Appendix~\ref{app:contrary}). A record also has limits: a completed review does not show its depth, and how a record is displayed changed what language-model judges asked for in a small pilot, an observation about models, not people (Appendix~\ref{app:record}).

\paragraph{The five requirements.} Each requirement in Table~\ref{tab:gaps} adopts an established mechanism where one exists. Non-bypassable placement follows complete mediation~\citep[\S I.A.3(c)]{saltzer1975}, so every governed action must pass the policy check, and the governed runtime paths must be stated. A closed decision set keeps the human boundary explicit without approving every action, but it is only as reliable as the classification of actions into it. Expiring delegation gives an agent authority for a limited scope and duration, so that an old grant cannot authorize work indefinitely. External verifiability can use inclusion and append-only consistency checks, which expose particular changes to a record~\citep[\S\S2.1.1--2.1.2]{rfc6962} but do not establish that it is complete. Attention accounting needs a policy that uses the declared unit, for example a review budget, and such a policy would also need empirical support and enforcement (Section~\ref{sec:limitations}).

A prototype separate from NOS tests selected enforcement conditions (Appendix~\ref{app:repro}); its results are not NOS evaluations. Section~\ref{sec:nos} turns to NOS.

\subsection{Implementation in NOS}
\label{sec:nos}

\begin{figure}[t]
\centering
\includegraphics[width=\linewidth]{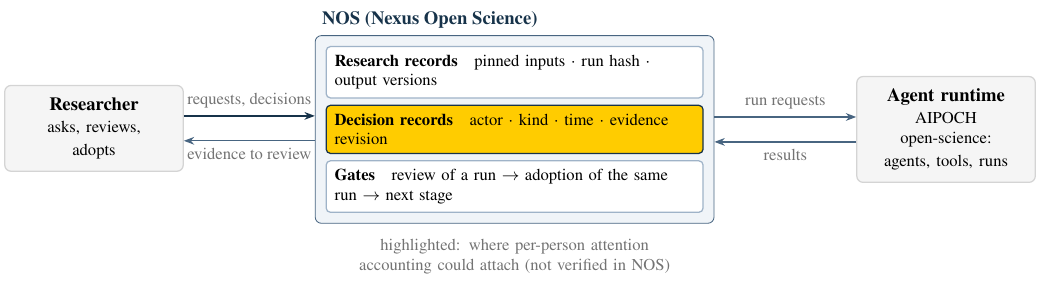}
\caption{NOS research-decision cycle (simplified), in three parts: the researcher decides, NOS records and gates, and the agent runtime executes. Per-person attention accounting could attach at the highlighted records; it has not been verified in NOS. Full architecture: Figure~\ref{fig:nos-architecture} (Appendix~\ref{app:apps}).}
\label{fig:nos-flow}
\end{figure}

We built Nexus Open Science (NOS) from these requirements. It has three parts (Figure~\ref{fig:nos-flow}): the researcher, who makes the decisions; NOS, which records them and gates the work; and the agent runtime, which executes it. For each part we state which requirements it gives a basis for and what has not been verified; Table~\ref{tab:nos-requirements} summarizes them.

\paragraph{Researcher.} The researcher makes the decisions on which reliability rests; NOS declares four kinds: a review of a run, the adoption of its result, a hold, and a stage decision on what work comes next. Each is recorded with the authenticated actor, time, and the evidence it concerns (a run hash for review, adoption, and hold; a stage report for a stage decision), which gives the closed decision set an application-level basis. Researchers can also log self-reported effort minutes, labeled measured or estimated, in categories that include review preparation and scientific review, though per-person accounting has not been verified.

\paragraph{NOS.} NOS keeps the records and the gates. A run executed by the runtime is recorded with the protocol and project criteria it applied, and a direct Python analysis with its input-file revisions, code, environment, logs, and outputs, each identified by content hashes, which gives external verifiability a basis. For a direct analysis, review and adoption are separate steps: a review records the run's hash, and a result can be adopted only after the run has completed and that same hash has been reviewed. On some paths a gate stops new analysis until the earlier stage is approved, a partial basis for non-bypassable placement. A stage decision can queue further work or a revision, or defer both; this is where attention accounting could limit new work. These mechanisms were not evaluated together as one end-to-end deployment.

\paragraph{Agent runtime.} AIPOCH's open-science runtime, source-pinned to version 0.34.1~\citep{aipochopenscience2026}, executes agents and tools. A configured submission gate is checked before work is sent to the runtime, extending the partial basis for non-bypassable placement to this path. Expiring, revocable grants of authority to agents have not been verified, so expiring delegation has no verified basis in NOS.

\begin{table}[t]
\caption{The five interface requirements in NOS, by part of the system. ``Supported by'' is a basis for the requirement, not a complete implementation; ``What remains'' lists what has not been verified in NOS.}
\label{tab:nos-requirements}
\centering\small
\begin{tabular}{@{}>{\raggedright\arraybackslash}p{0.16\linewidth}>{\raggedright\arraybackslash}p{0.13\linewidth}>{\raggedright\arraybackslash}p{0.34\linewidth}>{\raggedright\arraybackslash}p{0.27\linewidth}@{}}
\toprule
Requirement & Part & Supported by & What remains \\
\midrule
Non-bypassable placement & NOS (runs and analyses) & Gates before new analysis and before submission to the runtime, on some paths & Mediation of every governed path \\
A closed decision set & Researcher, NOS & Four declared decision kinds recorded with actor, time, and the run or stage report concerned; adopting a direct analysis needs a prior review of the same run & Covering every governed act; telling a person apart from an account or role \\
Expiring delegation & NOS (toward the agent runtime) & None verified & Expiring, revocable grants of authority to agents \\
External verifiability & NOS & Content-hashed records of protocol and criteria (runtime runs) and of inputs, code, environment, and outputs (direct analyses) & Published external commitments; record completeness \\
Attention accounting & Researcher, NOS & Stage decisions that queue or defer work; self-reported effort entries & Linking effort to decisions; per-person counts of outstanding review; refusing work when capacity is spent; atomic reservation \\
\bottomrule
\end{tabular}
\end{table}

Targeted unit tests checked these records and transitions with synthetic fixtures and a fake provider; real-runner checks were not executed, and the tests establish neither scientific validity nor human effects (Appendix~\ref{app:repro}). NOS is in closed beta usability testing (applications at \url{https://nos.bionexus.kr/download?locale=en}, with email and operator approval), and we plan to release its source.

\section{Limitations and future directions}
\label{sec:limitations}

We have not measured human attention, review time, or decision quality in a deployed workflow. The annotation study's selective coverage, twelve abstract-only annotations, model annotators with low agreement on two items ($\kappa$ of 0.32 and 0.13, on the first 29 papers only), human validation on a 9-paper sample only, procedural changes, and incomplete records rule out prevalence claims. The comparison covers a purposively selected set, so it establishes neither universal absence nor policy superiority. The pilot studied language-model judges, not human reviewers.

A recorded decision also does not establish meaningful oversight: automation can encourage complacency~\citep{parasuraman2010}, and responsibility can be assigned without effective control~\citep{elish2019}. Policies must therefore be evaluated prospectively by the quality and consequences of decisions, not compliance alone.

These limits set the future directions. The next step is to measure human review by linking NOS records to assignments, decisions, evidence revisions, and declared review periods. Recording when review starts, pauses, resumes, and ends would add detail, although linked evidence does not show what a person read.

Such measurements could inform policies: grouping related reviews, prioritizing consequential decisions, presenting changed evidence first, choosing validated automatic checks, requesting evidence, revising scope, or deferring work; reviewer-specific budgets and admission control need their own accounting and enforcement. None of these effects has been shown.

\section{Conclusion}
\label{sec:conclusion}

Research reliability rests on human understanding, judgment, and review, which draw on limited attention, yet the research reports and agent OS proposals we examined do not record that demand. We proposed five interface requirements connecting records of human work, in declared units, to management policies. We built NOS from this design; it implements the recording side, but per-person attention accounting has not been verified in it. Measuring attention demands and testing which policies help researchers remain empirical tasks.

\begin{ack}
This research was supported by a grant of the Korea Health Technology R\&D Project through the Korea Health Industry Development Institute (KHIDI), funded by the Ministry of Health \& Welfare, Republic of Korea (grant number: RS-2025-25457239).
\end{ack}
\clearpage
\bibliographystyle{plainnat}
\bibliography{references}
\clearpage
\appendix
\raggedbottom
\section*{Appendix}
\addcontentsline{toc}{section}{Appendix}

Appendices~\ref{app:coding} and~\ref{app:scans} support Section~\ref{sec:gap}; \ref{app:apps} and~\ref{app:repro}, Sections~\ref{sec:evidence} and~\ref{sec:nos}; \ref{app:applimits}, Section~\ref{sec:limitations}; \ref{app:transfer} and~\ref{app:neighbours}, Sections~\ref{sec:gap} and~\ref{sec:limitations}; \ref{app:record} and~\ref{app:contrary}, Section~\ref{sec:interface}; and \ref{app:pressure}, Section~\ref{sec:introduction}. The limits of the annotation records and literature comparisons apply throughout.

\section{Annotation study}
\label{app:coding}

\paragraph{The five ratios.} The annotation labels marked five of the 46 papers as permitting a ratio of successes to generated candidates. Checking each against its source showed that numerator and denominator can refer to different objects, populations, or generation rounds. Recounting the stored values cannot detect this, because it only checks that a value is present.

In GPT-Lab~\citep[pp.~3 and 6]{gptlab2023}, the denominator of 18 counts filtered reagents, whereas the numerator is a completed sensor; recipe generation and testing use yet another unit. In the protein-engineering study~\citep[pp.~5--6]{proteng2024}, 200 initial and 10 optimized variants give the generation counts, but the best variant reaching the target does not show that exactly one succeeded. For Robin, the retained preprint describes 30 initial drug candidates and a later generation round (\S2.2 and \S2.2.3, pp.~5--7), while the annotation table identifies the later journal publication, so the ratio's population is not established~\citep{robin2025}.

The lipid-design paper~\citep[pp.~4, 6, and 12]{lipid2024} reports approximately 20 million candidates and a later, restricted screening round; using the rounded first count as the denominator for all successes assumes a population. The peptide-design paper~\citep[pp.~6--7]{peptide2024} reports 50{,}000 sequences generated before deduplication and DPPH activity in six synthesized peptides, a relation specific to one assay.

The five ratios therefore share no common unit or population and cannot be compared across papers. A valid ratio must first define the candidate unit, generation round, success criterion, and treatment of untested candidates; successes among all generated candidates also differ from the success rate among tested candidates.

\paragraph{Pre-registration.} The pre-registration record specifies four annotation items, three reporting levels, a reliability check, and a small-sample decision rule, stated as fixed before search or annotation; that statement is a text field without an independently timestamped commit, so the order cannot be verified.

\paragraph{Inclusion.} Eligible papers were published in 2023 or later, in any domain, and had an AI system generate hypotheses or candidates, at least one validated by wet-lab experiment or public-data analysis. We searched OpenAlex with 11 queries and added four papers known in advance to be eligible, then searched arXiv with 6 queries and collected works citing five anchor systems; results were screened by keyword and these criteria. Of the 46 included papers, 29 came from the first OpenAlex search, 10 from the citation search, and 7 from arXiv; 34 were annotated from full text and 12 from abstracts only. Eight are outside biomedicine; a biomedical-only sensitivity analysis leaves each reporting rate inside its Wilson 95\% interval (percent of 46): D1 [22.7, 49.2], D2 [13.9, 37.9], D3 [20.9, 47.0], D4 [4.7, 23.0].

\begin{samepage}
\paragraph{The four items.}
\begin{itemize}\itemsep2pt
\item[D1] How many hypotheses or candidates did the generation stage produce, before filtering?
\item[D2] How many advanced to testing, and who selected them?
\item[D3] How many were actually tested?
\item[D4] Was the success criterion fixed before the results were seen?
\end{itemize}
\end{samepage}
Each item had three levels: \textsc{reported}, \textsc{partial}, and \textsc{not reported}. For counts, the instructions distinguished a printed integer from a derived count; D2 also required who selected, and D4 concerned when the criterion was fixed, so a count alone settles neither. The final table records D1, D2, D3, and D4 as reported in 16, 11, 15, and 5 papers; these are exploratory labels with the limits below.

\paragraph{Adjudication.} Two language-model annotators worked independently from differently framed prompts, each quoting the supporting text. Each disagreement was assigned a cause: \emph{scope ambiguity}, \emph{annotator error}, or \emph{paper ambiguous}. Where the quoted evidence supported one annotator's value, that value was adopted; otherwise, the more conservative level. This rule does not show whether a disagreement came from the paper, the annotation definition, or the prompt.

\paragraph{Reliability.} The pre-registration specified Cohen's $\kappa$ for each item; all four items are shown.

\begin{center}\footnotesize
\begin{tabular}{@{}lcccc@{}}
\toprule
between the two \emph{model} annotators & D1 & D2 & D3 & D4 \\
\midrule
Cohen's $\kappa$ & 0.68 & \textbf{0.32} & \textbf{0.13} & 0.78 \\
raw agreement & 0.80 & 0.55 & 0.46 & 0.93 \\
$n$ compared & 30 & 29 & 28 & 28 \\
\bottomrule
\end{tabular}
\end{center}

Agreement is low for D3 and D2, so the main text does not use their rates or ordering as principal evidence. $\kappa$ was computed on the first annotation block, 29 of the 46 papers; the other 17 were annotated later and have no $\kappa$. The reliability file gives item-level sample sizes of 30, 29, 28, and 28 for those 29 papers. The D2 and D3 disagreement records contain duplicate identifiers, and the retained annotator-level inputs cannot reconstruct every sample size, including D1's extra row (Appendix~\ref{app:applimits}).

\paragraph{Human validation.} The authors re-annotated a blinded sample of 9 papers on 4 items: 6 papers where the two model annotators disagreed and 3 where they agreed. The sample is deliberately enriched for hard cases, so its 47\% agreement with the automated annotation (17 of 36 items) is not an estimate for a random draw. An automated self-verification pass, not in the pre-registered procedure, then set 9 of the 36 items to a value neither annotator had given. Finally, the authors re-searched the full text for the 11 items still annotated as absent, promoting three: D1 moved from 15 to 16 and D4 from 3 to 5. Of the five final D4-positive papers, all in the validation sample, the initial annotator pairs support \textsc{reported} for only one; the other four depend on adjudication or re-search. Missing initial pairs for other papers prevent reconstructing a two-annotator-only result for the full corpus. The ratio labels did not change in the self-verification pass. The single all-four paper counts as 1 under the automated adjudication and 0 under the human re-annotation, which judged its D2 partial and D3 not reported.

\paragraph{Disagreement causes.} Across both annotation rounds (the first 29 papers and the later 17), the 63 disagreements were labelled scope ambiguity (26), annotator error (17), and paper ambiguous (20). The 46 labelled scope ambiguity or paper ambiguous cannot all be attributed to the papers rather than to the annotation instructions and prompts.

\section{Agent OS comparison}
\label{app:scans}

Table~\ref{fig:resources} records direct source locations for human-capacity mechanisms in the three OS proposals, and Table~\ref{tab:os-comparison} lists the accounting questions each leaves open.

\begin{table}[t]
\centering
\small
\begin{tabular}{@{}>{\raggedright\arraybackslash}p{0.19\linewidth}>{\raggedright\arraybackslash}p{0.34\linewidth}>{\raggedright\arraybackslash}p{0.39\linewidth}@{}}
\toprule
Proposal and location & Managed work or resources & Human-related mechanism \\
\midrule
AIOS \citep{aios2024}, pp.~3--4, \S3.3; p.~6, \S3.8 & LLM, memory, storage, and tool calls, with FIFO and round-robin scheduling & User confirmation before potentially destructive operations. Access-related calls are excluded from the scheduler in Fig.~3. \\
AOS \citep{aos2026}, pp.~21--22, \S6.14; pp.~31 and 33, \S9.9 and \S10.6 & Semantic resources explicitly include human-approval capacity. Scheduling explicitly includes human review slots. The same section discusses request-level FIFO head-of-line blocking under variable service times. & Requests route to accountable roles. Records include the approver, information presented, decision, and time. Policy addresses approver unavailability. \\
Towards an Agent OS \citep{towardsagentos2026}, pp.~5--6, \S{}IV-B and \S{}IV-D & Quotas on tokens, tool calls, wall-clock time, and cost & Calls are classified by reversibility, with elevated authorization for irreversible actions. This does not by itself require a human-only authority. \\
\bottomrule
\end{tabular}
\caption{Authors' comparison of the locally retained full texts; page numbers refer to those copies, including the COLM 2025 version of AIOS. AOS includes human capacity in its resource model and its scheduling. None of the three specifies how a particular person's load should be recorded to inform the management of review work.}
\label{fig:resources}
\end{table}

\begin{table}[t]
\centering
\small
\begin{tabular}{@{}>{\raggedright\arraybackslash}p{0.18\linewidth}>{\raggedright\arraybackslash}p{0.36\linewidth}>{\raggedright\arraybackslash}p{0.38\linewidth}@{}}
\toprule
Proposal & Relevant mechanism & Question left open in our comparison \\
\midrule
AIOS \citep{aios2024} &
Agent scheduling and resource management &
How would outstanding obligations affect admission of work requiring further review? \\
AOS \citep{aos2026} &
Human-approval capacity (\S6.14, p.~22), review slots (\S10.6, p.~33), and approval records &
How would reviewer-specific capacity be measured and reserved before further work? \\
Towards an Agent OS \citep{towardsagentos2026} &
Action reversibility and elevated authorization &
When does an authorization requirement consume a person's finite review budget? \\
\bottomrule
\end{tabular}
\caption{Our comparison of three agent OS proposals. Named human capacity, authorization, and reviewer-specific obligation accounting are distinct design elements. The final column lists accounting questions for possible management policies.}
\label{tab:os-comparison}
\end{table}

\section{Applications examined}
\label{app:apps}

\paragraph{Human evaluators.} Co-Scientist reports nine board-certified hematologists and oncologists evaluating 78 drug-repurposing hypotheses after a separate oncologist screening stage~\citep[p.~57, Supplementary \S4]{coscientist2026}. Agent Laboratory reports ten volunteer PhD students each evaluating three randomly assigned reports of fifteen generated~\citep[p.~11, \S4.1]{agentlab2025}. These evaluation procedures show that such information can be reported, not why other papers omit it, and are not comparable measures of candidate selection. Sections~\ref{sec:evidence} and~\ref{sec:gap} examine descriptions, not the amount of human work behind them.

As context for the annotation study, we fully read eight self-described AI scientists or co-scientists: a multi-agent co-scientist, an automated discovery system for biology, a data-driven discovery system, a virtual laboratory, two generations of an automated research pipeline, a multi-agent hypothesis generator, and an agent-based research assistant.

\begin{landscape}
\begin{figure}[p]
\centering
\includegraphics[width=0.85\linewidth]{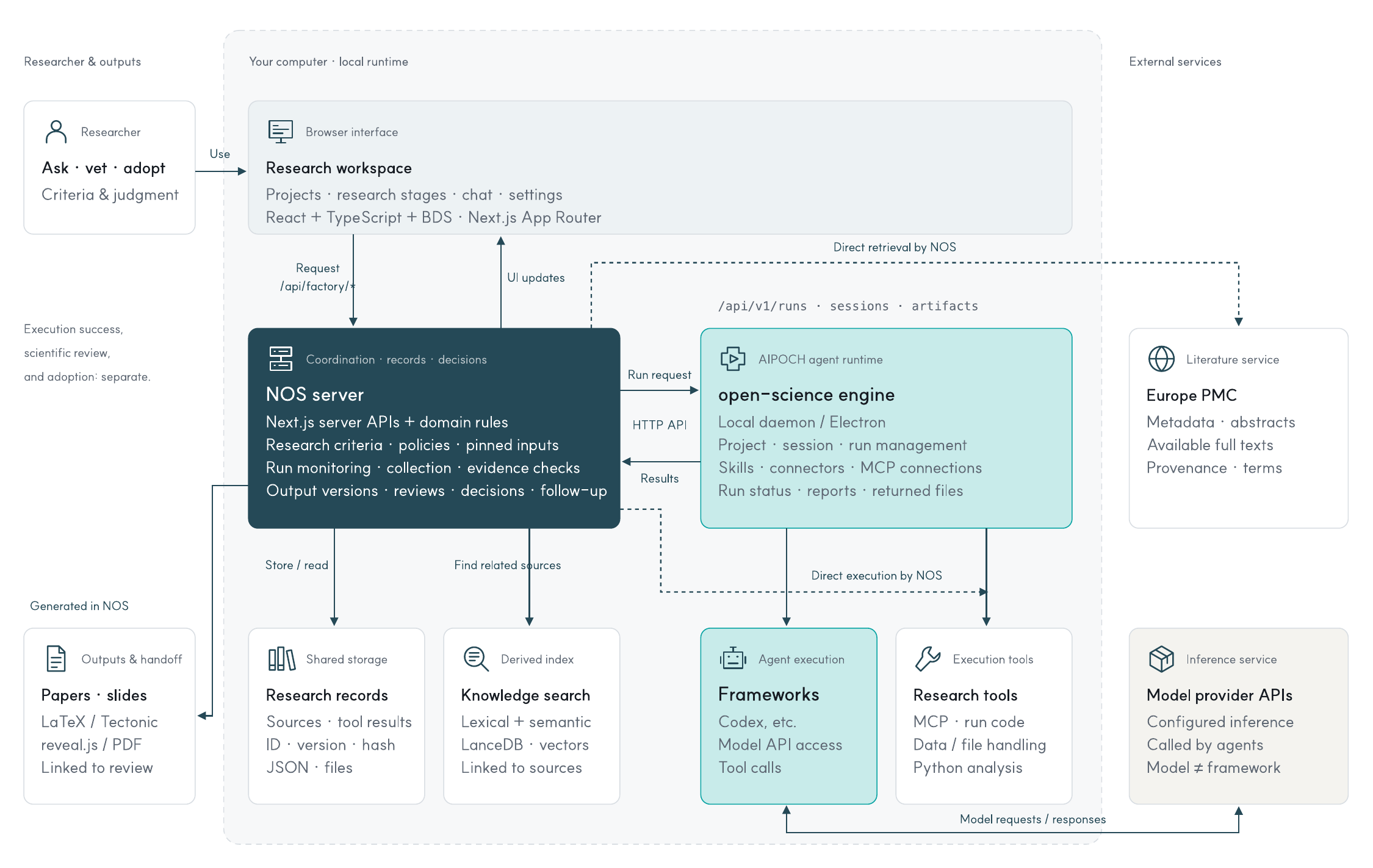}
\caption{The authors' NOS architecture, design baseline 1.2 (October 2, 2026), translated into English with nodes, connections, and layout unchanged. NOS manages research records and decisions around the AIPOCH open-science agent runtime; the October 6 specification keeps this division and adds MCP bridge and derived-index detail. A design snapshot, not an empirical evaluation. Artifact identifiers: Appendix~\ref{app:repro}.}
\label{fig:nos-architecture}
\end{figure}
\end{landscape}

\section{Reproduction and availability}
\label{app:repro}

The local research package contains the annotation tables, adjudication records, analysis scripts, and available extracted source texts. Its scripts recount labels and compare derived values with the manuscript, which catches numerical inconsistencies but not mismatched denominators or missing annotator records (Appendix~\ref{app:coding}).

\paragraph{Artifact identifiers.} The 46-paper inventory, with titles, identifiers, venues, years, source records, and annotation fields, is \path{research/10-evidence/data/codings_combined.csv}; stored reliability values are in \path{kappas.json} in the same directory. The record-judge responses and annotation script are in \path{research/60-experiment}, and neighbouring-paper scans use \path{research/scripts/scan_neighbours.py}. These are locations in the local research package, not links to a public release.

Code inspection used the prototype checkout at HEAD \path{932dc3a36a8640140676625007dbf02dbdb7a862}: the graph is in \path{packages/runtime/src/graph.ts}, the finite policy comparison in \path{packages/integration/test/differential.test.ts}, the queue cap in \path{packages/kernels/src/review/queue.ts}, and external-verification checks in \path{packages/kernels/test/at-external-verify.test.ts}, with the separate demonstration in \path{research/50-integration/checkpoint.mjs}. The 56 passes are 18 selected kernel tests, 36 runtime tests, and two integration tests. The checkout identifier does not establish a clean worktree or a complete execution environment for those runs.

NOS inspection used the local checkout at HEAD \path{40715c9765d6b3df30771fe9d74683cbeb4e88c9}. Relevant modules include \path{src/factory/engine.ts}, \path{analysis-service.ts}, \path{analysis-decisions.ts}, \path{process-chat-bridge.ts}, and \path{grp-types.ts}. Six selected test files, covering GRP, analysis execution gates, analysis, analysis decisions, stage-output provenance, and process-chat handoff, gave 114 unit passes, separate from the prototype results; three real-runner checks were not executed. The engine version comes from the setup script, not from a live run of that release. Figure~\ref{fig:nos-architecture} renders \path{src/app/architecture/SystemDiagram.tsx}, blob \path{4e729f73b31c74ed9471b90fae6e96e61a913dac}, in English, checked against \path{docs/architecture.md}. These identifiers describe inspected artifacts, not public availability or a complete environment snapshot.

A quotation checker normalizes whitespace and ligatures before matching passages to locally retained sources. Source availability depends on licence and publisher access, so a release must state which texts are included and which must be obtained separately. Token counts for the judge pilot need a tokenizer package; without it, that check is skipped.

The arXiv aggregation and OpenAlex snapshots are labeled August 21, 2026 in the local analysis script; independently timestamped retrieval records and the arXiv response bodies were not retained. Annual arXiv counts use \texttt{search\_query=cat:cs.AI AND} \texttt{submittedDate:[YYYY0101 TO YYYY1231]} and \texttt{opensearch:totalResults}~\citep{arxivstats2026}. The retained OpenAlex responses preserve their two queries, \url{https://api.openalex.org/works?filter=publication_year:1990-2025,type:article&group_by=publication_year} and \url{https://api.openalex.org/works?filter=publication_year:1990-2025,type:preprint&group_by=publication_year}. The reported comparisons use publication years 2015 and 2025~\citep{openalex2026}.

The research code and supporting materials are local and planned for public release; we have not verified a public runner or complete reproduction package, so readers cannot yet run the prototype tests below from a public release. NOS is in closed beta usability testing and we plan to release its source (Section~\ref{sec:nos}); neither establishes public reproducibility or empirical support for the proposed review controls.

\begin{figure}[htbp]
\centering
\includegraphics[width=\textwidth]{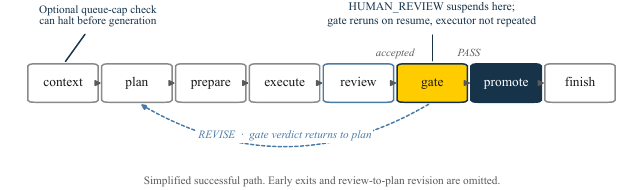}
\caption{Author-created schematic of the prototype execution path. Kernel verdicts choose branches in the fixed graph; a supplied pending-review queue enables the pre-execution cap check, without which the compatibility path is unguarded. Human review suspends the graph with checkpointed state, and on resumption in this path the gate is rechecked without rerunning the executor. Error and further revision paths are omitted. The prototype has no review-occasion boundaries or atomic reservation.}
\label{fig:runtime}
\end{figure}

\paragraph{Separate interface prototype.}
\label{sec:prototype}
This implementation is separate from NOS. Its execution graph fixes eight steps, or nodes, in code: context, plan, prepare, execute, review, gate, promote, and finish. Branches depend on runtime verdicts, not on a successor chosen by a submitted plan, and a human-review verdict suspends execution with its state saved in a checkpoint (Figure~\ref{fig:runtime}). This makes selected enforcement boundaries inspectable but does not establish complete mediation outside the graph.

Four refusal cases target earlier weaknesses: actor checks relying on an organization-supplied role table, no enforcing API for a prior success criterion, an audit chain verified only against itself, and queue pressure observed without a generation limit. Development notes report initial failures, but the retained commits combine tests with fixes and keep no separate pre-fix execution logs.

With a pending-review queue supplied, a count above the declared cap stops the run before the executor is called, and an equal or lower count passes; without the queue, the compatibility path does not enforce the cap. Existing queue entries are not prevented. A policy comparison using Cedar WebAssembly bindings 4.12.0~\citep{cedarwasm2026} found no disagreement over 180 finite input combinations, and removing each of four required gate kinds produced disagreements. This tests consistency and discrimination within that representation, not completeness or accuracy for real-world actions.

The external-checkpoint unit test is narrower: it shows that a rewritten chain can pass internal verification and checks that checkpoint functions exist, without asserting that they reject that chain. A separate demonstration verifies intact and modified logs. Independent publication and retention of commitments remain unestablished.

A verified role does not tell a person apart from an account or role. The application supplies criterion timing, and scoring need not use the registry. The cap counts a queue without a declared review occasion, and without atomic reservation between the capacity check and admission, concurrent generators can both pass. The audit chain does not protect all suspended execution state. These are limits of the demonstrated mechanisms, not a complete implementation of the five requirements.

\FloatBarrier

\section{Limitations of the annotation records}
\label{app:applimits}

The 47\% agreement in the human validation compares the authors' labels with the automated annotation on a sample enriched for hard cases, so it is not a reliability coefficient; the $\kappa$ values in Appendix~\ref{app:coding} are. Most annotator-level label pairs behind those $\kappa$ values were not retained. On the 20 rows where pairs survive, treating the disagreement table as the complete list of splits, and every other paper as agreement at the merged label, recovers the retained pairs on 17. In the other three, the annotators agreed that an item was absent, but the later automated self-verification pass upgraded it to present. The final table records adjudicated conclusions, not all original annotator responses, and these three cases do not bound reconstruction error among the missing pairs.

\section{Transferring workload controls}
\label{app:transfer}

This appendix supports the policy directions of Section~\ref{sec:limitations}. Transferring existing workload controls to scientific review requires explicit assumptions about assignment, time boundaries, and calibration. Scientific tasks may need particular expertise without making every reviewer irreplaceable. A review occasion can be declared as a session or time window rather than assumed to exist naturally. Workload estimates may use task classes or historical averages; prospectively recorded screening time is one such unit~\citep{shemilt2016}.

Learning-to-defer methods already model workload or limit per-expert assignments~\citep{falcon2026,deccaf2024}, but their evaluations do not calibrate capacity for scientific workflows. Agent scheduling and admission-control proposals limit execution~\citep{hivemind2026,acp2026}, but our selected comparison found no specification connecting them to a measured, reviewer-specific workload. An agent OS that controls dispatch could apply the management policies of Section~\ref{sec:limitations}, such as grouping related reviews, prioritizing consequential decisions, deferring work, or limiting admission of further work, before new review obligations arise. Routing, queuing, and validated automatic checks remain alternatives whose value depends on the task.

\section{The nearest neighbours}
\label{app:neighbours}

This appendix details the six nearby papers compared in Section~\ref{sec:gap}. It does not show that the combination of capabilities they address is absent from the wider literature.

\paragraph{Selection.} FALCON and DeCCaF are prior work cited by the oversight-capacity analysis~\citep{oversightcapacity2026}. HiveMind and ACP provide agent-scheduling and admission-control mechanisms~\citep{hivemind2026,acp2026}, and CARTOGRAPH a verification layer for autonomous discovery~\citep{cartograph2026}. This purposive sample is not a systematic search of scheduling research.

\paragraph{Scan definitions.} Table~\ref{tab:neighbours} reports a case-insensitive substring scan, with whitespace normalized before load and proximity counts. Load patterns: \texttt{attention}, \texttt{fatigue}, \texttt{workload}, \texttt{capacit}, \texttt{backlog}, \texttt{overload}. Producer-control patterns, summed over the extracted text: \texttt{back-?pressure}, \texttt{throttl}, \texttt{rate.?limit}, \texttt{admission}, \texttt{quota}. A load match was labeled person-associated if \emph{human}, \emph{person}, \emph{people}, \emph{expert}, \emph{reviewer}, \emph{analyst}, \emph{clinician}, \emph{operator}, \emph{annotator}, or \emph{user} occurred within 80 characters on either side. These substring rules can miss relevant discussion or associate unrelated terms, and do not establish a workload model.

\begin{table}[ht]
\centering
\footnotesize
\begin{tabular}{llrrr}
\toprule
& & \multicolumn{2}{c}{load vocabulary} & producer \\
\cmidrule(lr){3-4}
paper & role & all & person-associated & vocabulary \\
\midrule
FALCON \citep{falcon2026} & learning to defer & 153 & 80 & 0 \\
DeCCaF \citep{deccaf2024} & learning to defer & 46 & 32 & 0 \\
\citet{oversightcapacity2026} & guard policy & 59 & 40 & 0 \\
HiveMind \citep{hivemind2026} & agent scheduler & 8 & 0 & 82 \\
ACP \citep{acp2026} & admission control & 25 & 0 & 128 \\
CARTOGRAPH \citep{cartograph2026} & verification layer & 0 & 0 & 0 \\
\bottomrule
\end{tabular}
\caption{Our lexical scan of the retained full texts of the six selected papers. Under these rules, no paper has both person-associated load vocabulary and producer-control vocabulary. This describes the scan, not the absence of a mechanism; the substantive comparison rests on reading the designs.}
\label{tab:neighbours}
\end{table}

\paragraph{Workload and assignment.} FALCON includes cumulative workload in a constrained decision process and models fatigue when assigning tasks to a simulated human expert~\citep{falcon2026}. DeCCaF applies per-expert capacity constraints over batches~\citep{deccaf2024}. The oversight-capacity analysis links escalation history to simulated reviewer reliability, compares load-aware action-gating policies, and notes the need for human validation~\citep{oversightcapacity2026}. These are precedents for workload-aware assignment and gating, but none is calibrated to reviewers' obligations in scientific work.

\paragraph{Execution control and epistemic refusal.} HiveMind and ACP limit agent execution, which could support admission policies based on additional state~\citep{hivemind2026,acp2026}. CARTOGRAPH instead refuses when its basis for scientific verification is inadequate~\citep{cartograph2026}. The scan of its 63{,}538 retained characters finds no match in either vocabulary, yet its A-Lab audit table refers flagged claims for human review, another reason not to read zero matches as absence of human involvement. Epistemic uncertainty and an exhausted reviewer budget are distinct conditions that a controller could handle separately.

\paragraph{Scope of the proposal.} Existing research connects human workload models to assignment and action gating. The five interface requirements of Section~\ref{sec:interface} ask how records of human work can support attention accounting and management policies; reviewer-specific admission is one possible use. The comparison motivates that question without establishing universal absence, novelty by terminology, or superiority over other workload policies.

\section{Does a record change what a judge asks for}
\label{app:record}

The pilot examined how language-model judges, not people, respond when a research workflow is presented as a structured record or as prose. Automated filters may affect what reaches a reviewer, which motivates the measurement distinctions in Section~\ref{sec:measurement}; the pilot asks how such a filter responds to a record and gives no direct evidence about human reviewers.

\paragraph{Design.} Four conditions separate contrasts of form and content. \emph{Prose} is a published results narrative, verbatim. \emph{Record} presents the same campaign as the annotated items D1--D4 plus the outcome, leaving blank each field whose most frequent stored label across the 46 papers is \emph{not reported}; this rule is reproducible but inherits the annotation study's limitations. \emph{Record, silent} deletes the blank rows and is otherwise informationally identical; \emph{Record, full} fills them. Two items, three model families, ten repetitions, and four conditions gave 240 trials, with no parse failures or exclusions. Hypotheses, both naming measures, and the exclusion rule were recorded before response collection in two commits containing no output, the second restoring the intended execution order after a deviation in the first.

\paragraph{Promotion decisions.} Filling the fields left the promotion rate unchanged at 0.167. This aggregate combines opposite changes: one model promoted more when the fields were filled, another less, and the third stayed at the floor. In this small design the direction thus depended on the model, and the result does not support a general claim that records improve approval decisions.

\paragraph{Field naming.} The pre-registered primary measure is whether a judge named any of five fields. Judges did so in 12 of 60 prose trials, 50 of 60 with the blanks shown, 38 of 60 with the fields filled (0.63), and 6 of 60 (0.10) when the blank rows were deleted without changing the information, a deletion that also removed the field names. The filled record has no blanks, but where our extraction found no reported prior criterion, its prompt stated that absence; such statements reflect our extraction, not independent evidence about what the researchers did. The two items carry three and one such statements, with filled-condition naming rates of 0.77 and 0.50. These contrasts are consistent with labels and explicit statements of absence increasing field naming in the tested prompts; they do not isolate a general causal mechanism or show better decisions. The secondary measure, naming a field actually absent from what the judge saw (1, 50, and 5 of 60 in the prose, blank-shown, and blank-deleted conditions), is zero by construction when fields are filled, so it is reported only to make that dependence explicit.

\paragraph{The unit of analysis.} Repetitions within a family and item are not independent draws (same prompt, same model, uncontrolled temperature), so we report no test on the sixty (judge, item, repetition) cells, which would understate standard errors, and summarize over the six model-by-item clusters. On the primary measure, the form contrast moves the same way in five clusters and deleting the blank rows the other way in five, each tying in the sixth. A sign test over five untied clusters cannot fall below 0.06, and both contrasts reach that floor. The content contrast splits one up, two down, and three tied, the null reported above.

\paragraph{Limits.} Both source papers disclose D1--D3, so the prose-to-record contrast removes information present in the prose and cannot show that the record corrects overconfidence; the content contrast has no such confound. One judge shares a model family with the system that designed the study and stays at the floor. Temperature was not controlled, the design uses two items and single-call trials, and figures were excluded from the prose. The frozen response annotator misses word-order variants in 6 of 240 responses and was kept without post hoc retuning. A human-participant protocol was recorded but has not been run, because institutional ethics review was unavailable within the submission window.

\section{The same pressure outside this corpus}
\label{app:pressure}

The reliability problem of Section~\ref{sec:introduction}, human checks under growing output, reflects a pressure also visible outside our corpus, although in different populations. Stored arXiv API category-match counts for \texttt{cs.AI}, including cross-listings where applicable, rise from 1{,}117 in 2015 to 45{,}155 in 2025, about 40-fold~\citep{arxivstats2026}. Stored OpenAlex counts over the same years rise 5.6-fold for indexed works classified as preprints and 1.1-fold for those classified as articles~\citep{openalex2026}. These are snapshot-specific index counts, not censuses of world publication. The original arXiv API responses were not retained, and we did not reproduce the historical counts against the live indexes.

The organizers of the NeurIPS position-paper track describe the verification work that AI-generated submissions impose on reviewers~\citep{aigenpapers2026}. Their preliminary detector analysis flagged 273 of 969 submissions (28.2\%)\footnote{The source's prose gives 969 submissions; its Table~1 lists 971. We retain the denominator stated for the preliminary analysis.} with a Pangram v3.3.2 score of 100\% under its default window settings. That score denotes detector flags across windows, not a verified share of AI-written text or the final desk-rejection rate. Appendix~\ref{app:contrary} gives further, partly contrary evidence on review load; none of it establishes a causal effect of volume on decision quality, but together it motivates measuring the review work a particular workflow creates.

\section{Contrary evidence on review load}
\label{app:contrary}

\paragraph{Queues where the arithmetic is public.} Between fiscal years 2018 and 2025, the retained USPTO dashboard series show serialized patent filings rising 11.3\%, utility, plant, and reissue (UPR) examiner staffing 6.5\%, and unexamined UPR inventory 51\%~\citep{usptodashboard2026}. Filings are an annual flow, whereas staffing and inventory are year-end levels. The FY2027 budget describes a pendency emergency~\citep{uspto2026}. These changes do not isolate causes: processing time, staffing, and queue policy could all affect inventory.

\paragraph{Consistency and aggregate reviewer supply.} NeurIPS submissions grew more than fivefold between the 2014 and 2021 consistency experiments, while estimated disagreement in duplicated-paper samples was 25.9\% and 23.0\%~\citep{consistency2023}. The authors read this as broad consistency, given the small earlier sample, not as improvement. A 2015 biomedical peer-review model estimated aggregate reviewer supply exceeding demand by 15--249\% across four scenarios, while review work was concentrated~\citep{kovanis2016}. These results concern different populations and establish neither a causal relation between volume and decision quality nor evenly available reviewer capacity.

\paragraph{Mixed clinical findings.} These six selected clinical publications are heterogeneous and not a systematic review; for Sokolovskaya, Hanna, Kasalak, and Shah we checked only the published abstracts. A reading-speed pilot reported more major misses under faster reading~\citep{sokolovskaya2015}. Hanna reported greater examination volume on shifts with major discrepancies~\citep{hanna2018}, and Kasalak workload above each radiologist's usual level on days with identified errors~\citep{kasalak2023}. Shah reported no statistically significant correlation between on-call resident study volume and major discrepancy rate~\citep{shah2010}.

Buist's results and discussion describe no clear association between interpretive volume and sensitivity, but lower false-positive rates among higher-volume readers~\citep{buist2011}. Cornford's conference abstract reports higher recall and lower positive predictive value in the lowest-volume group, but lower first-read cancer detection in the highest-volume group~\citep{cornford2009}. These outcomes do not form one inverted-U relationship. Reading speed, shift workload, and annual reader volume are distinct exposures, as are between- and within-reader comparisons. The findings establish neither a capacity threshold for scientific review nor decision density as a transferable measure.

\end{document}